\documentclass[11pt,a4paper]{article}
\usepackage[margin=2.3cm]{geometry}
\usepackage[T1]{fontenc}
\usepackage{amsmath,amssymb,amsthm,stmaryrd}
\usepackage{booktabs,graphicx,enumitem,xcolor,mathrsfs,tabularx}
\usepackage{tikz,pgfplots}
\pgfplotsset{compat=1.17}
\usetikzlibrary{arrows.meta}
\pgfdeclarelayer{background}\pgfsetlayers{background,main}
\usepackage[hidelinks,colorlinks,urlcolor=blue!60!black,linkcolor=black,citecolor=blue!60!black]{hyperref}
\usepackage{authblk}
\newtheorem{theorem}{Theorem}
\newtheorem{proposition}[theorem]{Proposition}

\theoremstyle{definition}\newtheorem{definition}[theorem]{Definition}
\theoremstyle{remark}\newtheorem*{remark}{Remark}
\DeclareMathOperator{\clip}{clip}\DeclareMathOperator{\pa}{pa}\DeclareMathOperator{\conv}{conv}\DeclareMathOperator{\interior}{int}
\newcommand{\R}{\mathbb{R}}\newcommand{\Z}{\mathbb{Z}}
\newcommand{\Ev}{\mathscr E}\newcommand{\Sh}{\mathscr S}\newcommand{\Dist}{\mathscr D}
\newcommand{\XOR}{\mathrm{XOR}}\newcommand{\OR}{\mathrm{OR}}\newcommand{\TWO}{\mathrm{TWO}}
\newcommand{\cat}{\mathcal C}\newcommand{\cov}{\mathcal M}
\newcommand{\coneg}{{\sim}}\newcommand{\down}{{\downarrow}}
\newcommand{\tv}[1]{\llbracket #1\rrbracket}
\newcommand{\xneg}{x^{-}}
\title{A Paraconsistent Logic of Contexts for Feed-forward Neural Networks:  a Kochen--Specker Analogue of Layerwise Representation and Reconciliation}
\author{David Windridge} 
\affil{Middlesex University London, Department of Computer Science, \newline The Burroughs, Hendon, London NW4 4BT, UK.} 
\date{December 2026} 

\begin{document}
\maketitle

\begin{abstract}
We show that the internal logic of a sheaf topos can be constituted as a natural, layerwise and general logic for classical feed-forward networks in which early layers evaluate {\em overlapping contexts with unique local constraints that need not be jointly satisfiable}. Later layers act to reconcile these contexts to the extent that the discrimination problem requires it. Our exemplar paradigm is a classical ReLU classifier that represents a zero-loss solution of a simple binary problem but whose weights implicitly encode the 18-vector quantum mechanical Kochen--Specker set of Cabello, Estebaranz and Garc\'ia-Alcaine. Treating this network via quantum sheaf theory,  with step activations the network's output condition effectively demands a global section of a presheaf that has none, and so no real input is passed; however with ReLU activations the network demands only  a {\em compatible family of local distributions}, with the positive class a global section in full agreement. 

This finding generalizes; every layered feed-forward network, with any activation, may be considered to define a presheaf of local constraints whose global sections are the inputs meeting a given output condition, and we provide a universal truth-value theorem of which the KS result is an instance.  Each assignment of unit values thus has a truth value whose Heyting negation expresses undecidability and whose co-Heyting negation is {\em paraconsistent}, serving to locate conflicting contexts while preserving useful inference.  We demonstrate for continuous networks, that the {\em properties expressible at successive layers form a decreasing chain of sublogics, in which refutation necessarily weakens with depth}. We evaluate  for a simple case, finding that training forces the activation contexts of same-class inputs to converge with depth, whereas without training they diverge. We discuss the consequences of this perspectival  shift for verification, abstention and explanation.
\end{abstract}

\section{Introduction}\label{sec:intro}

A classifier must, at the output, terminate in a suitable class verdict, one that does exist at the input. Accordingly, within a typical neural classifier, the first layers of a feed-forward network are regarded, in the standard view, as computing multiple partial views of an input (i.e. the features at differing degrees of abstraction), with finale decisions made at the output. In this paper we will seek to characterize this  learned  behavior in logical terms, in which each view involves only some subset of the available input units, with, in these earlier stages, {\em nothing forcing these views to be mutually consistent}. Consistency conditions are only imposed later, and only to the extent that the output requires it. This paper proposes that the appropriate logic for such a system is not Boolean logic but rather the internal, intuitionistic logic of a {\em sheaf topos}, in which truth is assigned context by context and the passage from {\em local} to {\em global} is made explicit in terms of the notion of paraconsistency, in which refutation weakens with depth over a chain of sublogics.

We firstly illustrate this via an exemplar case in which local consistency and global consistency separate completely for a plausible learning problem that  implicitly embeds a standard paradox of  Quantum theory, namely the Kochen--Specker (KS) theorem~\cite{ks1967}. The KS exhibits finite sets of measurements for which every individual measurement context can be given consistent values while no assignment is consistent across all contexts simultaneously. Abramsky and Brandenburger~\cite{ab2011} demonstrated that this  statement can be rendered in terms of the content {\em sheaves} (defined in Section~\ref{sec:sheaf}): local sections exist, whereas a global section does not. However, nothing in this formulation of the KS theorem is specific to quantum mechanics, and the same structure has been identified in relational databases and constraint satisfaction~\cite{abramsky2014} within classical settings.

We demonstrate this absence of a global sheaf within a classical ReLU network. Section~\ref{sec:network} hence constructs a standard binary classification problem and gives  a three-hidden-layer network that solves it with zero loss, but a network whose weights implicitly encode the 18-vector KS set of Cabello {\em et al.}~\cite{cabello1996}. In this case, the network is susceptible to direct interpretation: the first hidden layer thus evaluates 18 features shared between nine contexts, the middle layers test each context separately, and the output assesses whether all nine tests agree. Replacing the ReLU units by step function activations makes that request unsatisfiable for every real input. ReLU units allow this condition to be met, because the units may take fractional values, and the network uses exactly this freedom to classify correctly. While the example is contrived, it serves to isolate the sheaf mechanism: {\em the early layers can represent a family of contexts that no classical two-valued assignment can satisfy, and the later layers decide how much of that family must be reconciled.}

Sections~\ref{sec:sheaf} and~\ref{sec:topos} hence describe this network in sheaf-theoretic and topos-theoretic terms. Section~\ref{sec:general} demonstrates that this sheaf-theoretic translation  is not confined to the exemplar but is rather a {\em universal} description of feed-forward networks, one in which  assignment of unit values  has a truth value whose Heyting negation expresses undecidability and whose co-Heyting negation is  paraconsistent, precisely locating conflicting contexts while maintaining inference.  Section~\ref{sec:reconcile} then studies reconciliation as a function of depth.

Together,   Section~\ref{sec:general} and Section~\ref{sec:reconcile}  thus set out a novel contextual logical paradigm for understanding the layerwise behavior of feed-forward neural networks.

\subsection{Contributions}\label{sec:contrib}
\begin{enumerate}[nosep,label=\arabic*)]
\item A ReLU network that is a zero-loss solution (and a stationary point of gradient descent) for a specified binary problem, and which implements the KS test for the set of Cabello {\em et al.} (Section~\ref{sec:network}).
\item A proof that no input in $\R^4$ satisfies the output condition under step activations, and an exact computation showing that precisely one input attains output 1 under ReLU activations (Theorems~\ref{thm:step} and~\ref{thm:unique}).
\item A reading of this contrast in the Abramsky--Brandenburger framework: step activations test for a global section, ReLU activations for a compatible family of local distributions (Section~\ref{sec:sheaf}).
\item A reading in the logic of the sheaf topos, using both of its negations. The Heyting negation gives a failure of excluded middle. The co-Heyting negation gives a precise sense in which contexts are {\em paraconsistent}, and locates the conflict (Section~\ref{sec:topos}).
\item A general theory covering every layered feed-forward network: a presheaf representation (Theorem~\ref{thm:universal}), a truth-value theorem of which the KS result is an instance (Theorem~\ref{thm:truth}), an identification of the relaxation gap with contextuality (Proposition~\ref{prop:relax}), and a filtration of logics by depth (Theorem~\ref{thm:filtration}). 
\item An account of the output layer as a partial reconciliation of contexts, with supporting experimental evidence (Section~\ref{sec:reconcile}).
\end{enumerate}

\subsection{Related work}\label{sec:related}
\paragraph{Sheaves and toposes for neural networks.} Sheaf neural networks~\cite{hansen2020,bodnar2022} place sheaves on the {\em data} graph in order to generalize graph convolution; cf~\cite{ayzenberg2025} for a survey. The  sheaves described here instead characterize the network itself. The closest work in this respect is that of Bosca and Ghrist~\cite{bosca2026}, who construct a cellular sheaf from arbitrary feed-forward ReLU networks, showing that the forward pass is the unique harmonic extension of the input. Theorem~\ref{thm:universal} below is a set-valued relative of that encoding. Our interest is different, however: we impose conditions on the output and study the {\em obstruction} to a global section, together with the logic of partial consistency. Belfiore and Bennequin~\cite{belfiore2021} associate a Grothendieck topos to a network, with a site built from its architecture graph, and Villani and McBurney~\cite{villani2024} place ReLU networks in a pretopos of piecewise-linear functions and describe their internal language. The topos-based literature is surveyed in~\cite{jia2024}. We are not aware of earlier work that uses contextuality, or the pair of Heyting and co-Heyting negations, to describe a classical feed-forward network in terms of paraconsistency.

\paragraph{Contextuality in machine learning.} Contextuality has been studied as a resource and an inductive bias for {\em quantum} models~\cite{bowles2023,anschuetz2023}, and quantum-like contextuality has been measured in the predictions of a language model~\cite{lo2024}. Here the network is fully classical, and the contexts are {\em internal} to it.

\paragraph{Piecewise-linear structure.} That a ReLU network is affine on the cells of a polyhedral complex is well known~\cite{montufar2014,balestriero2018,grigsby2022}. Section~\ref{sec:cells} treats these cells as contexts.

\paragraph{What is and is not claimed.} We do not claim that a classical network is physically contextual. A forward pass always assigns every unit a definite value. What can fail to exist globally, however, is an assignment meeting a set of local {\em requirements}, and it is to these requirements that the terms {\em context} and {\em contextuality} refer in the following.

\section{An illustrative classical network embodying a quantum paradox}\label{sec:network}

\subsection{The motivating classical binary classification problem}\label{sec:problem}

We consider a standard feed-forward ReLU network with three hidden layers and unit widths 4--36--27--9--1, traversing from input to output. It is presented with two classes in $\R^4$. The positive class is sampled from an isotropic Gaussian with mean
\[
x^\ast=(-\tfrac12,\tfrac12,\tfrac12,\tfrac12),
\]
and the negative class from an isotropic Gaussian with mean $\xneg=(\tfrac14,\tfrac14,\tfrac14,\tfrac14)$. Both have small standard deviation $\sigma$, and we refer to $\sigma\to0$ as the point-mass limit. An input is classified as positive when the output $y$ is greater than 0.

While inherently contrived, this is a feasible learning problem, and one straightforward to solve: the classes are fully linearly separable for arbitrary samplings of training data, and the set of zero-loss solutions is therefore highly degenerate; which one is reached depends on the initialization. For exemplar purposes, we are interested one in one particular member of the degenerate set, the learned network specified in Appendix~\ref{app2}. We first consider the related step-function network of Appendix~\ref{app1}. The former is not proposed as a learned solution, since step functions provide no useful gradient. However, we shall show that it directly embodies, via neural logic tests, the KS theorem of quantum theory. We then show that the latter, ReLU based, network repeats this logic over the integer space while representing a feasible learned solution of the motivating classification problem.

\subsection{The Kochen--Specker theorem}\label{sec:ks}

In quantum mechanics a complete projective measurement on a four-level system corresponds to an orthogonal basis of a four-dimensional space, and exactly one of its four outcomes occurs at measurement. The question is therefore whether these outcomes could be pre-assigned: i.e. can every vector be given a value 0 or 1, {\em independent of the basis in which it is measured}, such that each basis contains exactly one 1? The KS theorem states that, in general, this cannot be the case. The outcomes of quantum measurements therefore cannot be read as revealing pre-existing values that are {\em independent of context}, and there is no possible joint distribution over such values with the required marginals. (The analogous statement for Bell scenarios is due to Fine~\cite{fine1982}.)

Cabello {\em et al.}~\cite{cabello1996} gave a particularly economical proof using 18 vectors arranged in nine orthogonal bases. We denote by $T_C$ the table whose nine columns $C_1,\dots,C_9$ are these bases. Each vector appears in exactly two columns, as listed in the third column of Table~\ref{tab:vec}; $T_C$ may hence be fully reconstructed from Table~\ref{tab:vec}. The {\em no-go} statement of the KS theorem is that there is no binary completion of $T_C$ such that {\em (i) the value 1 appears exactly once per column} and {\em (ii) cells containing the same vector receive the same value}.

As neural logic, this test may be directly implemented via the network in Appendix~\ref{app1}. The first hidden layer has one unit $n_i$ for each vector $w_i$. The remaining layers test, for every column $c$ of $T_C$, whether the total activation
\[
\Sigma_c=\sum_{i\in C_c} n_i
\]
satisfies $0<\Sigma_c<2$, and the output is 1 only when all nine tests succeed.

\subsection{The step network always outputs 0, as required by the KS Theorem}
\begin{theorem}\label{thm:step}
For every input $x\in\R^4$, the step-function network gives $y=0$.
\end{theorem}
\begin{proof}
\begin{enumerate}[nosep,label=(\arabic*)]
\item For any real $x$, each $n_i=H(w_i\cdot x)\in\{0,1\}$. The value of $x$ determines which neurons are active, but can never give rise to a non-binary activation.
\item Each $\Sigma_c$ is therefore an integer in $\{0,\dots,4\}$. The only integer with $0<\Sigma_c<2$ is 1, so $y=1$ would require $\Sigma_c=1$ for all nine columns, giving $\sum_{c}\Sigma_c=9$.
\item Each neuron belongs to exactly two columns, so, with $N$ the number of active neurons, $\sum_{c}\Sigma_c=\sum_{i}2\,n_i=2N$.
\item Steps (2) and (3) give $2N=9$, which is impossible. Hence $y=0$.\qedhere
\end{enumerate}
\end{proof}

\begin{remark}
The proof uses no specific property of $x$ and no particular threshold: per-neuron biases, or the convention $H(0)=1$, leave it unchanged. It requires only (i) two-valued first-layer outputs, (ii) one neuron shared by both of its columns, and (iii) an odd number of columns with every vector in exactly two of them. This is the parity proof of~\cite{cabello1996} recast as a network. In this case, the obstruction is as mild as it can feasibly be: 8 of the 9 tests can succeed simultaneously (for example, the input $(-2,-1,2,2)$ achieves this, with column totals $(2,1,1,1,1,1,1,1,1)$).
\end{remark}

\subsection{The ReLU network and its implicit implementation of the KS test}\label{sec:relu}

The network of Appendix~\ref{app2} mirrors the step network using  standard ReLU units, $R(z)=\max(0,z)$, and thus presents a {\it feasible network training endpoint} in the sense of  having a learning gradient implicit in the activations. Here, pairs of first-layer units combine to give the clipped value $n_i=\clip(w_i\cdot x,0,1)$. The second and third layers compute for each column a tent function
\begin{equation}\label{eq:tent}
\XOR_c=\max\bigl(0,\,1-|\Sigma_c-1|\bigr),
\end{equation}
which is 1 when $\Sigma_c=1$ and falls linearly to 0 at $\Sigma_c=0$ and $\Sigma_c=2$. The output is $y=R\bigl(\sum_c\XOR_c-8\bigr)$.

\begin{proposition}\label{prop:int}
For every integer input $x\in\Z^4$, and in particular every binary input, the ReLU network gives the same output as the step network. Hence $y=0$ on all such inputs.
\end{proposition}
\begin{proof}
For integer $x$, $w_i\cdot x$ is an integer, and $\clip(z,0,1)=H(z)$ for integers $z$, so each $n_i$ equals its step counterpart. Then $\Sigma_c$ is an integer, where the tent function equals the step-based XOR. With binary XOR values, $R(\sum_c\XOR_c-8)$ equals the nine-input AND. Theorem~\ref{thm:step} then gives $y=0$.
\end{proof}

Clipping in the first layer is essential here; a single unit $R(w_i\cdot x)$ would give 4 for $x=w_i=(1,1,1,1)$, and the network would no longer follow the step rules even on binary inputs.

While the network gives an output of 0 for all integer inputs, as required for a network implementation of  the KS theorem, it nonetheless gives an output 1 for samples from the positive class. 

\subsection{A non-integer input that passes the implicit KS test}\label{sec:cex}
\begin{proposition}\label{prop:cex}
At $x^\ast=(-\tfrac12,\tfrac12,\tfrac12,\tfrac12)$, the ReLU network outputs $y=1$.
\end{proposition}
\begin{proof}
At $x^\ast$, $n_1=n_2=n_5=\tfrac12$. Also $n_{10}=n_{11}=1$ (with $w\cdot x^\ast=1$) and $n_{18}=1$ (with $w\cdot x^\ast=2$, clipped to 1). The other twelve neurons have $w\cdot x^\ast\le0$ and are 0. Table~\ref{tab:cex} shows that every column total equals 1, so each $\XOR_c=1$ and $y=R(9-8)=1$.
\end{proof}

\begin{table}[h]
\centering\small
\begin{tabular}{llll}
\toprule
Column & Neurons (orthogonal basis) & Activations at $x^\ast$ & Sum \\
\midrule
$C_{1}$ & $n_{1}$, $n_{2}$, $n_{3}$, $n_{4}$ & $\tfrac12 + \tfrac12 + 0 + 0$ & 1 \\
$C_{2}$ & $n_{1}$, $n_{5}$, $n_{6}$, $n_{7}$ & $\tfrac12 + \tfrac12 + 0 + 0$ & 1 \\
$C_{3}$ & $n_{3}$, $n_{8}$, $n_{9}$, $n_{10}$ & $0 + 0 + 0 + 1$ & 1 \\
$C_{4}$ & $n_{7}$, $n_{8}$, $n_{11}$, $n_{12}$ & $0 + 0 + 1 + 0$ & 1 \\
$C_{5}$ & $n_{2}$, $n_{5}$, $n_{13}$, $n_{14}$ & $\tfrac12 + \tfrac12 + 0 + 0$ & 1 \\
$C_{6}$ & $n_{9}$, $n_{11}$, $n_{14}$, $n_{15}$ & $0 + 1 + 0 + 0$ & 1 \\
$C_{7}$ & $n_{4}$, $n_{10}$, $n_{16}$, $n_{17}$ & $0 + 1 + 0 + 0$ & 1 \\
$C_{8}$ & $n_{6}$, $n_{12}$, $n_{16}$, $n_{18}$ & $0 + 0 + 0 + 1$ & 1 \\
$C_{9}$ & $n_{13}$, $n_{15}$, $n_{17}$, $n_{18}$ & $0 + 0 + 0 + 1$ & 1 \\
\bottomrule
\end{tabular}
\caption{Column totals at $x^\ast=(-\tfrac12,\tfrac12,\tfrac12,\tfrac12)$. Every column sums to exactly 1.}
\label{tab:cex}
\end{table}

\paragraph{Why parity no longer applies.}
Step (3) of the proof of Theorem~\ref{thm:step} still gives $\sum_c\Sigma_c=2\sum_i n_i$, but $\sum_i n_i$ is now $3\cdot\tfrac12+3\cdot1=4.5$ rather than an integer, so $2\sum_i n_i=9$ is consistent. The half-valued neurons give a fractional (probabilistic) assignment over each basis, which KS sets allow, unlike a $0/1$ assignment. Fractional assignments of this kind also appear in the noncontextuality analysis of the same 18-ray set~\cite{kunjwal2015}.

\begin{theorem}[Uniqueness]\label{thm:unique}
$x^\ast$ is the only input in $\R^4$ at which the ReLU network outputs 1.
\end{theorem}
\begin{proof}[Proof (computer-assisted, exact)]
Since $0\le\XOR_c\le1$, $y=1$ holds exactly when $\Sigma_c=1$ for all nine columns. As $n_i=\clip(w_i\cdot x,0,1)$ is piecewise linear with rational coefficients, the statement ``$\Sigma_1=\dots=\Sigma_9=1$ and $x\neq x^\ast$'' is a formula of quantifier-free linear real arithmetic, which is decidable. The solver Z3~\cite{z3}, which works in exact rational arithmetic, reports it unsatisfiable (Appendix~\ref{app3}).
\end{proof}

\subsection{The network solves the learning problem with zero loss}\label{sec:learn}
At the negative mean, six columns have total 1 and three have total $\tfrac32$, so $\sum_c\XOR_c=\tfrac{15}{2}$ and $y=R(\tfrac{15}{2}-8)=0$.

\begin{proposition}\label{prop:zero}
In the point-mass limit with squared loss, target 1 for the positive class and 0 for the negative class, the network of Appendix~\ref{app2} has zero loss. It is a global minimizer, and every parameter gradient computed by backpropagation vanishes there. Moreover $y>0$ whenever $\lVert x-x^\ast\rVert_\infty\le0.038$, and $y=0$ whenever $\lVert x-\xneg\rVert_\infty\le0.068$.
\end{proposition}
\begin{proof}
The outputs $y(x^\ast)=1$ and $y(\xneg)=0$ match the targets. The gradient of a squared loss is a sum of terms proportional to the residuals, all of which are zero, whatever subgradient convention is used for $R$. The last two claims were verified exactly with Z3 (cf Appendix~\ref{app3}).
\end{proof}

Thus for any $\sigma$ small compared with $0.038$ the network effectively separates the two classes, and errors occur only for exceptional stochastic outliers; empirically, at $\sigma=0.01$ we observed no errors over 40{,}000 samples.

The KS network network thus constitutes a {\em legitimate} end-point of training in the sense that weights initialized with the indicated parametrization would not change under gradient descent: we are not claiming that this is in anyway a {\em natural} learning end-point\footnote{In terms of sensitivity, $y$ is continuous and unique, so inputs infinitesimally near $x^\ast$ would give values below 1. For perturbations drawn uniformly from $[-10^{-3},10^{-3}]^4$ (cf Appendix~\ref{app4}) the mean output is $0.993$, and for $[-10^{-2},10^{-2}]^4$ it is $0.93$. The network is  not simply detecting the direction of $x^\ast$, since the input multiples $\lambda(-1,1,1,1)$ with $\lambda=\tfrac14,\tfrac34,1,2$ all give $y=0$. Empirically probing learning in the immediate parametric neighborhood by adding Gaussian noise of standard deviation $0.01$ to all 1{,}441 parameters finds gradient descent reaching a loss below $10^{-10}$ in 20 of 20 runs, at a terminating point no farther from the KS network than its point of initialization. }. Rather, the KS network is here an existence result;  nothing in either the ReLU architecture or its training objective excludes weights with this logical structure.

\subsection{Indications of a deeper theory}

We have hence arrived at a classical ReLU network that solves a standard binary classification problem but which nonetheless implicitly implements the test of the KS Theorem. A key  reading of the KS Theorem within quantum theory is that {\em value attribution is context-dependent}: observables corresponding to the same vector in different columns of $T_C$ need not have equal values, {\em because the columns correspond to different measurement contexts}. Consistency is hence local rather than global, and  contextual interpretations of quantum theory motivated by the KS theory (e.g.~\cite{ib1998})  seek to describe the {\em relationships between regions of local consistency}.

Translating this insight into neural terms, we may hence interpret the indicated ReLU network's intermediate layers as performing a set of {\em local} (i.e. context-dependent) consistency checks that cannot all be passed by two-valued units, with the output layer nonetheless demanding  them to be reconciled. Sheaf theory is the branch mathematics of designed to capture exactly this relationship between local and global consistency checking. In the following section, we demonstrate how  this sheaf theoretic interpretation may be applied to the illustrative network under consideration and, ultimately, to all feed forward ReLU networks.

\section{Sheaf-theoretic interpretation}\label{sec:sheaf}

\subsection{Posets, presheaves and sheaves in brief}\label{sec:primer1}
A {\em poset} is a set with a partial order, in our case of sets of units ordered by inclusion. A {\em presheaf} $F$ on a poset assigns to each element $U$ a set $F(U)$, whose members are called {\em sections over $U$}, and to each inclusion $V\subseteq U$ a {\em restriction} map $F(U)\to F(V)$, written $s\mapsto s|_V$, compatibly with composition. It is useful in the current context to consider  a table of partial activation vectors in which $F(U)$ is the set of permitted joint values of the units in $U$, with the restriction $s|_V$ being a `forgetting' of some of the coordinate values.

Given a collection of sets $C_1,\dots,C_m$ (e.g. the columns in $T_C$), a family of sections $s_c\in F(C_c)$ is {\em compatible} if $s_c$ and $s_{c'}$ agree when restricted to $C_c\cap C_{c'}$. A presheaf is a {\em sheaf} if every compatible family arises by restriction from exactly one section over the union; the pieces are then said to {\em glue}. A {\em global section} is a section over the totallity. Partial activation vectors with no constraints always glue. Partial activation vectors that must each satisfy a local rule, however, may not glue, and this gap between local and global is our central concern in the following.

\subsection{The KS quantum measurement scenario and contextuality}
We adopt the framework of~\cite{ab2011}, in which {\em contextuality} constitutes an {\em obstruction} to the existence of global sections.
\begin{itemize}[nosep]
\item \textbf{Measurements:} $X=\{v_1,\dots,v_{18}\}$, the 18 vectors of the Cabello, Estebaranz and Garc\'ia-Alcaine set (equivalently, the 18 first-layer features of the Step-function network).
\item \textbf{Contexts:} the nine columns $C_1,\dots,C_9$ of $T_C$. Each vector lies in exactly two contexts, and two contexts share at most one vector.
\item \textbf{Outcomes:} $O=\{0,1\}$.
\item \textbf{Event sheaf:} $\Ev(U)=O^U$, with restriction of functions. $\Ev$ is a genuine sheaf: assignments that agree on overlaps glue uniquely.
\item \textbf{Admissible sections:} the network's rules define a subpresheaf $\Sh\subseteq\Ev$ with
\[
\Sh(C)=\Bigl\{s:C\to\{0,1\}\ :\ \textstyle\sum_{v\in C}s(v)=1\Bigr\}
\]
on each context $C$, and with restrictions of these sections on smaller sets.
\end{itemize}
So $\Sh(C)$ has four elements, one for each choice of the active vector. A global section is a map $s:X\to\{0,1\}$ with $s|_C\in\Sh(C)$ for every $C$. We write $\Gamma(\Sh)$ for the set of these. The KS statement is that $\Gamma(\Sh)=\varnothing$: there are $4^9$ ways to choose an admissible section in every context, and none of them is compatible.

\subsection{Layerwise examination of the step function network: no global section}\label{sec:stepsheaf}
\begin{itemize}[nosep]
\item \textbf{Hidden Layer 1} gives a map $a:\R^4\to\Gamma(\Ev)$, $a_x(v)=H(v\cdot x)$. There is one neuron per vector, shared by its two columns, so agreement on overlaps holds by construction. This sharing implies that noncontextuality is implicit in the network architecture.
\item \textbf{Hidden Layer 2--3:} $\XOR_c(x)=1$ exactly when $a_x|_{C_c}\in\Sh(C_c)$, so each XOR unit tests whether the restriction to one context is admissible.
\item \textbf{Output (AND):} $y(x)=1$ exactly when $a_x$ passes every local test, that is, $a_x\in\Gamma(\Sh)$.
\end{itemize}
The set of accepted inputs is therefore $a^{-1}\bigl(\Gamma(\Sh)\bigr)=a^{-1}(\varnothing)=\varnothing$. The argument uses only the emptiness of $\Gamma(\Sh)$, not the map $a$, so it holds for any two-valued first layer whatever.

The parity proof of Theorem~\ref{thm:step} is an All-vs-Nothing argument: every admissible section satisfies $\sum_{v\in C}s(v)=1\pmod 2$, and adding the nine equations over $\Z_2$ gives $0=1$. Arguments of this kind can be detected by a non-vanishing \v{C}ech cohomology class~\cite{abklm2015,amb2011}.

\subsection{ReLU network: compatible families without gluing}\label{sec:relusheaf}

Extending this layerwise reasoning to the ReLU network immediately requires an extension to the treatment of sections: 

\paragraph{Values in $[0,1]$.} With the clipped first layer, output 1 requires $\sum_{v\in C}n(v)=1$ for every column. Restricted to one context, such an $n$ is a {\em distribution (in fact, a probability distribution)} over the four admissible sections,
\[
e_C(s_v)=n(v),\qquad e_C\in\Dist\bigl(\Sh(C)\bigr)\cong\Delta^3,
\]
where $\Dist(S)$ denotes the set of finitely supported probability distributions on $S$, and $s_v$ is the section in which $v$ is active. The ReLU network therefore no longer tests for a section of $\Sh$. It tests for a compatible family of the {\em presheaf of distributions} $\Dist\circ\Sh$.

\paragraph{Compatibility, rather gluing is now the central consideration.} Sharing a neuron between two contexts forces them to give the same marginal on their common vector. This is the no-signaling (no-disturbance) condition, and since contexts overlap in at most one vector it is all that is required for compatibility. The families that achieve output 1 are exactly the points of the polytope 
\begin{equation}\label{eq:P}
P=\bigl\{\,n\in[0,1]^{18} : Mn=\mathbf 1\,\bigr\}
\end{equation}
that the first layer is able to reach, with $M$  the $9\times18$ incidence matrix of contexts and vectors. $M$ is of rank 9, and so $P$ is 9-dimensional. A global section of $\Dist\circ\Sh$ would be a distribution on $\Gamma(\Sh)$ with marginals $e_C$. Since $\Gamma(\Sh)=\varnothing$, no point of $P$ has one. Every family that achieves output 1 is therefore {\em strongly contextual} in the sense of~\cite{ab2011}.

\paragraph{Adopting a change of coefficients.} Every column of $M$ contains two 1s, so $\mathbf 1^{\mathsf T}M=2\cdot\mathbf 1^{\mathsf T}$, and $Mn=\mathbf 1$ implies $2\sum_i n_i=9$, impossible over $\Z_2$ and over $\Z$. Over $\R$, where 2 is invertible, it instead  merely fixes $\sum_i n_i=4.5$; an algebraic realization of the statement that {\em half-valued neurons escape parity checks}. This is hence the mechanism by which  the positive class centroid $x^\ast$ is to able defeat the parity checks of the later layers to provide an output of 1 within the ReLU activated version of the KS network.

\subsection{The network under  Born-rule activation}
The application of the network to quantum probabilities can be made explicit by assuming a {\it Born-rule activation}, rather than the previous Step or ReLU activations. With $\hat w_i$ and $\hat x$ the normalized vectors, let
\[
n_i(x)=\frac{(w_i\cdot x)^2}{\lVert w_i\rVert^2\,\lVert x\rVert^2}=\bigl|\langle\hat w_i,\hat x\rangle\bigr|^2 .
\]
Each column is an orthogonal basis, so the squared components of the unit vector $\hat x$ along it sum to 1. Every nonzero input then gives output 1, and corresponds to a strongly contextual point of $P$. In the quantum case all states thus satisfy every context, while none admits a global assignment. The {\em ReLU network may hence be considered to  lie between the classical and quantum extremes}  in contextuality terms (Table~\ref{tab:act}).

\begin{table}[h]
\centering\small
\begin{tabularx}{\textwidth}{l*{3}{>{\raggedright\arraybackslash}X}}
\toprule
Activation & Value structure & What output 1 tests for & Inputs giving output 1 \\
\midrule
Step & $\{0,1\}$ (deterministic) & Global section of $\Sh$ & None (Thm.~\ref{thm:step}) \\
Clipped ReLU & $[0,1]$, piecewise linear & Compatible family of $\Dist\circ\Sh$ & Only $x^\ast$ (Thm.~\ref{thm:unique}) \\
Born rule & $[0,1]$, quadratic, normalized & Compatible family of $\Dist\circ\Sh$ & All $x\neq0$ \\
\bottomrule
\end{tabularx}
\caption{How the choice of activation changes the sheaf-theoretic question the network answers.}
\label{tab:act}
\end{table}

In each case the sharing of neurons provides agreement on overlaps. {\em Only for binary activations does agreement on overlaps amount to gluing into a global section, and only that kind of gluing is ruled out.}

\section{Intuitionistic logic considerations within the sheaf topos}\label{sec:topos}

\subsection{The relationship between toposes and intuitionistic logic}\label{sec:primer2}
A {\em topos} is a category that acts sufficiently like the category of sets for mathematics to be formulated inside it via its {\em internal language}. The presheaves on a fixed poset form a topos, as do the sheaves on a topological space~\cite{maclane1994}. A critical difference from sets and set-based logic, however, is in the notion of {\em truth}. In sets a proposition is true or false (i.e. Boolean), whereas in a topos a truth value records {\em where} it holds, for instance the set of contexts on which it is satisfied, or the open region of input space on which it is (robustly) satisfied.

These truth values form a {\em Heyting algebra}. Conjunction and disjunction are now intersection and union. The negation $\neg p$ is the now the {\em largest truth value} incompatible with $p$, and the implication $p\Rightarrow q$ is the largest truth value whose conjunction with $p$ lies below $q$. Because $\neg p$ must itself be a legitimate truth value (a family of contexts closed under restriction, i.e. an open region), $p\vee\neg p$ may fall short of the top value $\top$ (equivalent to the Boolean `true'). The law of excluded middle hence fails within a Heyting algebra, and with it the inference from $\neg\neg p$ to $p$. The logic is termed {\em intuitionistic}: $p$ is asserted only when there is local evidence for it, and lack of refutation is {\em not} evidence~\cite{sep-int}.

\paragraph{Two forms of negation.} For presheaves on a poset the truth values also form a {\em co-Heyting algebra}, with a second negation: $\coneg p$ is the {\em smallest} truth value satisfying $p\vee\coneg p=\top$~\cite{reyes1996}. For $\coneg$ it is the law of non-contradiction that can fail. The {\em boundary}
\[
\partial p = p\wedge\coneg p
\]
may be nonzero, so $p$ and $\coneg p$ can hold together without every other proposition following. This is the defining feature of a {\em paraconsistent} logic.  Heyting negation, by contrast, is {\em paracomplete}: it leaves gaps rather than overlaps. Networks, it will transpire, turn out to need both.

\subsection{Truth values in the presheaf topos}
We follow the topos-theoretic approach to the KS theorem initiated by Isham and Butterfield~\cite{ib1998} and developed in a different direction by Heunen, Landsman and Spitters~\cite{hls2009} (see also~\cite{nlab-ks}), but enacted over a finite poset of unit sets. Let, therefore, $\cat$ be the poset of {\em faces}: nonempty sets of vectors contained in some context, ordered by inclusion.  $\cat$ has 117 elements, whose minimal elements are the 18 singletons $\{v\}$. We work in the presheaf topos $\widehat{\cat}=\mathbf{Set}^{\cat^{\mathrm{op}}}$, with $\Ev(V)=\{0,1\}^V$ and $\Sh(V)$ the set of restrictions to $V$ of admissible sections of any context containing $V$.

Truth values are {\em down-sets} of $\cat$, meaning families of faces closed under passing to smaller faces. A family of regions closed under finite intersections and arbitrary unions is called a {\em frame}. A {\em locale} is a frame regarded as a generalized space, in which {\em regions} are primary and points secondary. Down-sets form a frame, as do the open subsets of input space used in Section~\ref{sec:inputlogic}, and every frame is a Heyting algebra. We denote the set of faces contained in $V$ as $\down V$ . Then
\[
\neg D=\{V\in\cat:\ \down V\cap D=\varnothing\},\qquad
\coneg D=\bigcup\{\down V:\ V\notin D\}.
\]
An assignment $a\in\{0,1\}^{18}$ has as its {\em truth value of consistency}
\[
p_a=\tv{a\in\Sh}=\{V\in\cat:\ a|_V\in\Sh(V)\},
\]
the family of faces on which $a$ is locally admissible. It is a down-set because $\Sh$ is a subpresheaf.

\subsection{Consistency is not-not-true, and paraconsistent}\label{sec:nn}
\begin{proposition}\label{prop:nn}
For every $a\in\{0,1\}^{18}$:
\begin{enumerate}[nosep,label=(\roman*)]
\item $p_a\neq\top$, $\neg p_a=\bot$ and $\neg\neg p_a=\top$, so that $p_a\vee\neg p_a\neq\top$;
\item $\partial p_a\neq\bot$, and the vectors lying in $\partial p_a$ are exactly those belonging to a context that $a$ fails to satisfy.
\end{enumerate}
\end{proposition}
\begin{proof}
Each vector lies in a context that has sections in which it is 1 and sections in which it is 0, so $\Sh(\{v\})=\{0,1\}$ and every singleton is in $p_a$. By Theorem~\ref{thm:step} (whose proof applies to any assignment), $a\notin\Gamma(\Sh)$. The claims are now the case of Theorem~\ref{thm:truth}(iv) below in which the scenario is that of $T_C$.
\end{proof}

We also confirm both parts of the proposition via exhaustive  enumeration of all $2^{18}=262{,}144$ assignments; the best that any assignment can do is to satisfy 8 of the 9 contexts, with 234 assignments doing so.

In the internal logic of the presheaf topos, then, the proposition ``this assignment is a valuation'' is never true and never refutable. Interpreted through  Heyting negation, the KS theorem is a failure of excluded middle rather than a contradiction. Interpreted through  {\em co}-Heyting negation, the KS theorem is a contradiction, but a {\em contained} one: $p_a\wedge\coneg p_a$ is nonzero, yet it is confined to the units of the failing contexts and does not spread to the rest of the network. It is in this sense that we call contexts {\em paraconsistent}: each is internally consistent, but together they are not; {\em useful inference remains possible regardless}.

\paragraph{Local existence, global absence.} Every $\Sh(V)$ is nonempty, so by Kripke--Joyal semantics~\cite{maclane1994} the internal statement $\exists s\in\Sh$ holds, while externally $\Gamma(\Sh)=\varnothing$. {\em The output layer of the step network hence asks the external question; the internal logic, and the layers below the output, see only the local ones}.

\subsection{Booleanization via double-negation sheafification}\label{sec:booleanisation}
The gap between $p$ and $\neg\neg p$ can be removed by changing the topos. A {\em sieve} on $U$ is a down-set of faces contained in $U$. It is {\em $\neg\neg$-dense} if its double negation, computed within $\down U$, is everything. Here that means exactly that it contains every singleton of $U$. Declaring dense sieves to be coverings gives a new topos, $\mathrm{Sh}_{\neg\neg}(\widehat{\cat})$, whose logic is Boolean, together with a {\em sheafification} functor $\mathbf a$ into it. Since a face is covered by its singletons,
\[
\mathrm{Sh}_{\neg\neg}\bigl(\widehat{\cat}\bigr)\;\simeq\;\mathbf{Set}^{X},\qquad (\mathbf aF)(U)=\prod_{v\in U}F(\{v\}),
\]
and so $\mathbf a\Sh(U)=\{0,1\}^U=\mathbf a\Ev(U)$ for every face $U$. In particular $\Gamma(\mathbf a\Sh)=\{0,1\}^{18}$ although $\Gamma(\Sh)=\varnothing$. Forcing the logic to be classical does not resolve the KS obstruction; it {\em erases} it entirely, by discarding every constraint that involves more than one unit. In neural terms, a Boolean account of the first layer sees units one at a time, and it is precisely the joint constraints, the contexts, that are lost.

\subsection{Truth over input space}\label{sec:inputlogic}
For networks with continuous activations there is a second natural topos, $\mathrm{Sh}(\R^d)$, the sheaves on input space. Its truth values are open sets. For a property $\varphi$ of inputs we write
\[
\tv{\varphi}=\interior\{x:\varphi(x)\},\qquad \neg U=\interior(\R^d\setminus U).
\]
So $x\in\tv\varphi$ exactly when $\varphi$ holds throughout some neighborhood of $x$. {\em Internal truth is robust truth.}

\begin{proposition}\label{prop:relu-int}
For the ReLU network, $\tv{y=1}=\bot$ in $\mathrm{Sh}(\R^4)$, while $\tv{y>\theta}$ is an open neighborhood of $x^\ast$ for every $\theta<1$.
\end{proposition}
\begin{proof}
The first claim follows from Theorem~\ref{thm:unique}, but it also has a direct proof that uses no computation and shows how it depends on the KS theorem. Suppose $\{y=1\}$ contains a nonempty open set. The 36 hyperplanes $w_i\cdot x\in\{0,1\}$ have nowhere dense union, so $\{y=1\}$ contains an open ball $B$ meeting none of them. On $B$, each $n_i$ is constantly 0, constantly 1, or equal to $w_i\cdot x$; denote $i$ {\em mid} in the latter case. For a column $C$ with mid indices $M_C$ and $k_C$ units constantly 1,
\[
1=\Sigma_C=k_C+\Bigl(\sum_{i\in M_C}w_i\Bigr)\cdot x\qquad\text{for all }x\in B,
\]
so $\sum_{i\in M_C}w_i=0$. The vectors in a column are orthogonal and nonzero, hence linearly independent, so $M_C=\varnothing$. All $n_i$ are then binary on $B$ with exactly one active in each column, which contradicts Theorem~\ref{thm:step}. The second claim follows from the continuity of $y$.
\end{proof}

Perfect agreement of all nine contexts is thus internally {\em false}, although it holds at the point $x^\ast$; the topos registers only what survives perturbation. What the classifier actually uses is the weaker proposition $y>0$, which is robustly true around $x^\ast$. The Born-rule network is the opposite case. There (setting $y(0)=0$) $\tv{y=1}=\R^4\setminus\{0\}$, which is $\neg\neg$-true but not $\top$. Table~\ref{tab:truth} collects these values.

\begin{table}[h]
\centering\small
\begin{tabularx}{\textwidth}{>{\raggedright\arraybackslash}X>{\raggedright\arraybackslash}Xll}
\toprule
Proposition & Truth value & Negation & Double negation \\
\midrule
Consistency $p_a$ of a binary assignment, in $\widehat{\cat}$ & Proper nonempty down-set & $\bot$ & $\top$ \\
$y=1$, clipped ReLU, in $\mathrm{Sh}(\R^4)$ & $\bot$ & $\top$ & $\bot$ \\
$y=1$, Born rule, in $\mathrm{Sh}(\R^4)$ & $\R^4\setminus\{0\}$ & $\bot$ & $\top$ \\
\bottomrule
\end{tabularx}
\caption{Truth values of full agreement in the two toposes.}
\label{tab:truth}
\end{table}

\section{A general logic for feed-forward networks}\label{sec:general}

The KS network and associated binary classification task was hand-architected  in order to render its contexts visible and susceptible to treatment in contextuality terms. We will now demonstrate that contexts, local sections, and both form of negations are present in {\em every} layered feed-forward network. While individual the components of the analysis are elementary, and several have standard counterparts in other fields, the novel claim here is hence that they {\em together constitute an argument for a single, layerwise logic of feed-forward networks}.

\subsection{Constraint scenarios}
\begin{definition}\label{def:scenario}
A {\em constraint scenario} $(X,\cov,O,\Sh)$ consists of a finite set $X$ of units, a family $\cov$ of nonempty subsets of $X$ (the {\em contexts}) that covers $X$ and in which no member contains another, a set $O$ of values, and for each $C\in\cov$ a set $\Sh(C)\subseteq O^C$ of {\em admissible} local assignments. A {\em face} is a nonempty subset of a context. For a face $V$ let $\Sh(V)$ be the set of restrictions to $V$ of members of $\Sh(C)$, over all contexts $C\supseteq V$. Then $\Sh$ is a presheaf on the poset $\cat$ of faces, and
\[
\Gamma(\Sh)=\{a\in O^X:\ a|_C\in\Sh(C)\text{ for all }C\in\cov\}.
\]
\end{definition}

\begin{figure}[t]
\centering
\begin{tikzpicture}[x=1cm,y=1cm,font=\footnotesize,
 u/.style={circle,draw=green!40!black,fill=green!12,minimum size=0.75cm,inner sep=0pt},
 t/.style={draw=orange!65!black,fill=orange!18,rounded corners=2pt,minimum width=2.5cm,minimum height=0.6cm},
 o/.style={draw=red!55!black,fill=red!12,rounded corners=2pt,minimum width=2.4cm,minimum height=0.75cm,align=center},
 a/.style={-{Stealth[length=4pt]},gray!70!black}]
\foreach \i/\y in {1/1.3,2/0,3/-1.3} \node[u] (u\i) at (0,\y) {$u_{\i}$};
\node[t] (t1) at (4.4,1.3) {$u_1+u_2=1$?};
\node[t] (t2) at (4.4,0) {$u_2+u_3=1$?};
\node[t] (t3) at (4.4,-1.3) {$u_1+u_3=1$?};
\node[o] (y) at (9.2,0) {$\sum_c T_c>\theta$?};
\foreach \p/\q in {1/1,2/1,2/2,3/2,1/3,3/3} \draw[a] (u\p) -- (t\q.west);
\foreach \q in {1,2,3} \draw[a] (t\q.east) -- (y.west) node[pos=0.4,above,font=\scriptsize] {$T_{\q}$};
\node[align=center,font=\footnotesize\bfseries] at (0,2.3) {Shared units};
\node[align=center,font=\footnotesize\bfseries] at (4.4,2.3) {Contexts};
\node[align=center,font=\footnotesize\bfseries] at (9.2,2.3) {Reconciliation};
\node[align=center,text width=3.2cm] at (0,-2.5) {represent several contexts at once};
\node[align=center,text width=3.4cm] at (4.4,-2.5) {local truth:\\ each can be satisfied};
\node[align=center,text width=4.2cm] at (9.2,-2.5) {global demand:\\ no binary $u$ passes if $\theta=2$};
\end{tikzpicture}
\caption{Context and reconciliation in the smallest scenario with an obstruction (Specker's triangle). Any two of the three local requirements can be met by binary units, but not all three. The threshold $\theta$ sets how many must be reconciled. The KS network has the same form with 18 shared units, nine contexts and $\theta=8$.}
\label{fig:schema}
\end{figure}
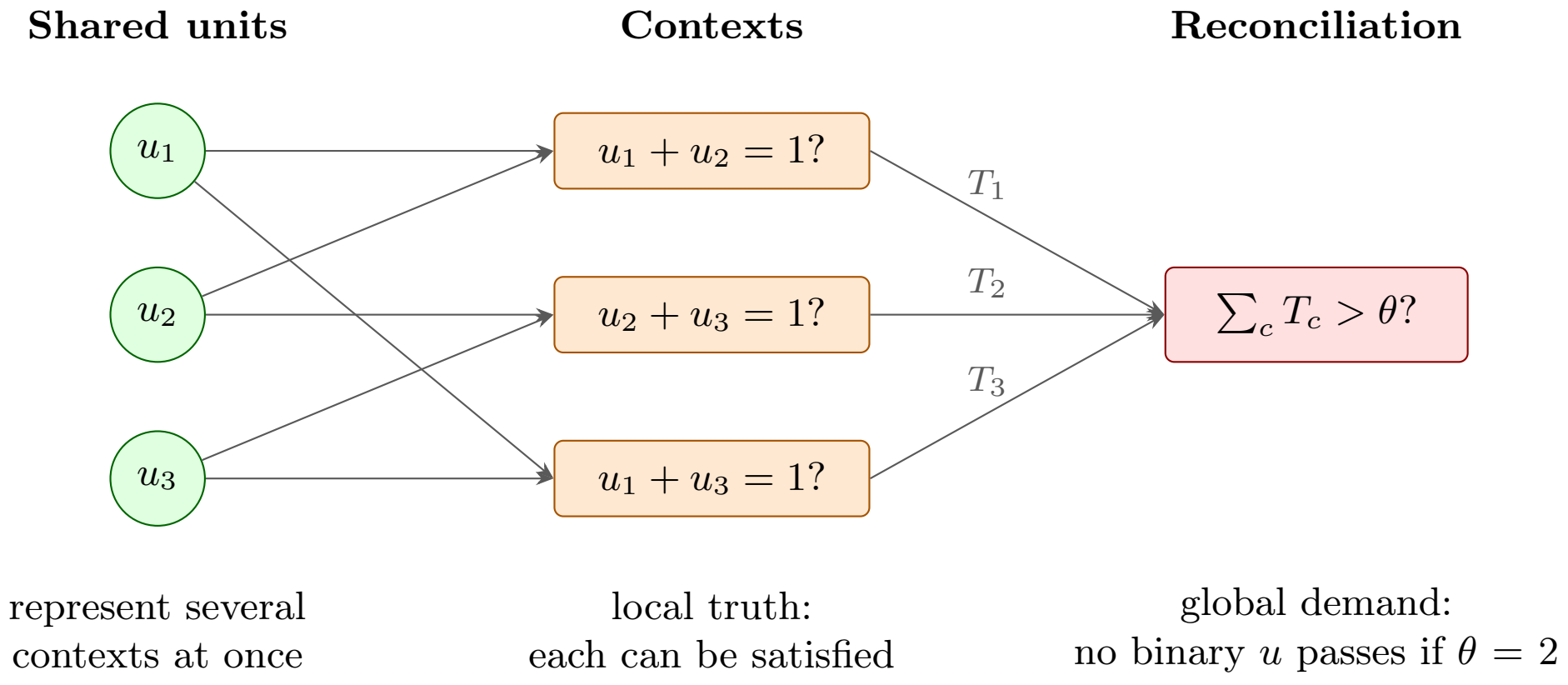

\paragraph{A minimal example.} Let $X=\{u_1,u_2,u_3\}$, let the contexts be the three pairs, and require exactly one active unit in each (Figure~\ref{fig:schema}). This is Specker's triangle~\cite{liang2011}. Each pair has two admissible assignments, but $\Gamma(\Sh)=\varnothing$, since three contexts with every unit in two of them give $2N=3$. With values in $[0,1]$ and the requirement that each pair sums to 1, there is exactly one solution, $(\tfrac12,\tfrac12,\tfrac12)$. All the phenomena of Sections~\ref{sec:network}--\ref{sec:topos} are already present; what the KS set adds is that its constraints are realized by orthogonal bases, and hence by quantum measurements.

\subsection{Every layered network is a presheaf of local constraints}
Consider a layered network with units $X=X_0\sqcup\dots\sqcup X_L$, where $X_0$ are the inputs. Each unit $j$ in layer $\ell\ge1$ has a nonempty set of parents $\pa(j)\subseteq X_{\ell-1}$ and a function $f_j:\R^{\pa(j)}\to\R$, for instance $f_j(z)=R(w_j\cdot z+b_j)$. No assumption is made on the activation. We assume every unit has a child or a parent, so that it lies in some context. An {\em output condition} is a set $\varphi\subseteq\R^{X_L}$, for instance ``class $k$ has the largest logit''. We represent it by adding one {\em verdict unit} $v$, with $\pa(v)=X_L$ and $f_v$ the indicator function of $\varphi$.

\begin{theorem}[Presheaf representation]\label{thm:universal}
Let $C_j=\{j\}\cup\pa(j)$ for each non-input unit $j$, including $v$. Let $\Sh(C_j)$ be the graph of $f_j$, and let $\Sh_\varphi$ be the same except that the sections over $C_v$ are required to have value $1$ at $v$. Then these are constraint scenarios, and:
\begin{enumerate}[nosep,label=(\roman*)]
\item evaluation on the input units is a bijection $\Gamma(\Sh)\cong\R^{X_0}$, whose inverse is the forward pass;
\item it restricts to a bijection $\Gamma(\Sh_\varphi)\cong\{x\in\R^{X_0}:N(x)\in\varphi\}$.
\end{enumerate}
Hence an output condition is attainable by some input if and only if $\Sh_\varphi$ has a global section.
\end{theorem}
\begin{proof}
If $C_j\subseteq C_k$ with $j\neq k$, then $j\in\pa(k)$, so $k$ is one layer above $j$. But $C_j$ also contains a unit one layer below $j$, which is not in $C_k$. So no context contains another. An assignment $a$ lies in $\Gamma(\Sh)$ exactly when $a(j)=f_j(a|_{\pa(j)})$ for every non-input $j$. By induction on layers, $a$ is then determined by $a|_{X_0}$, and any choice of $a|_{X_0}$ extends. This proves (i). Requiring $a(v)=1$ selects those inputs with $N(x)\in\varphi$, which proves (ii).
\end{proof}

A classification is thus the existence of a global section, and the forward pass is the act of gluing. For $\Sh$ alone gluing always succeeds. It is the {\em demand} $\varphi$ that can obstruct it, just as in the KS network it is the demand $y=1$. Deciding whether $\Gamma(\Sh_\varphi)$ is empty is the network verification problem, which is NP-complete for ReLU networks with linear output conditions~\cite{katz2017}. There is therefore no cheap general test for the obstruction, which matches the known relationship between global sections and constraint satisfaction~\cite{abramsky2014}.

The step-function KS scenario of Section~\ref{sec:sheaf} is obtained from Theorem~\ref{thm:universal} by keeping only the first-layer units and recording, as contexts, what the later layers require of them. The same can be done at any layer: its units are the $X$, the units above it are detectors $T_c$, each reading a context, and $\Sh(C)$ is the set of local patterns that the detector accepts.

\subsection{Truth values of assignments}
\begin{theorem}[Truth values]\label{thm:truth}
Let $(X,\cov,O,\Sh)$ be a constraint scenario, $a\in O^X$ any assignment, and $p_a=\{V\in\cat:a|_V\in\Sh(V)\}$.
\begin{enumerate}[nosep,label=(\roman*)]
\item $p_a=\top$ if and only if $a\in\Gamma(\Sh)$.
\item $\neg p_a$ consists of the faces with {\em no} singleton in $p_a$, and $\neg\neg p_a$ of the faces with {\em every} singleton in $p_a$.
\item $\coneg p_a$ is generated by the failed contexts: $\coneg p_a=\bigcup\{\down C: C\in\cov,\ a|_C\notin\Sh(C)\}$.
\item If each value $a(u)$ is admissible on its own, that is, $\{u\}\in p_a$ for all $u\in X$, then $\neg p_a=\bot$ and $\neg\neg p_a=\top$. Moreover $a$ is a global section if and only if $\partial p_a=\bot$, and the units lying in $\partial p_a$ are exactly those belonging to a failed context.
\end{enumerate}
\end{theorem}
\begin{proof}
(i) Contexts are faces, and admissibility restricts from contexts to faces. (ii) A nonempty down-set contains a singleton, so $\down V$ meets a down-set $D$ exactly when $D$ contains a singleton $\{u\}$ with $u\in V$. Applying this to $D=p_a$ gives $\neg p_a$, and applying it to $D=\neg p_a$ gives $\neg\neg p_a$. (iii) If $V\notin p_a$ and $C\supseteq V$ is a context, then $C\notin p_a$, because $p_a$ is a down-set. So the union of all $\down V$ with $V\notin p_a$ is already generated by contexts. (iv) The first statement follows from (ii). By (iii) the singletons in $\coneg p_a$ are those of failed contexts, and by hypothesis all of them lie in $p_a$, so they are the singletons of $\partial p_a$. The set of failed contexts is empty exactly when $a$ is global.
\end{proof}

Theorem~\ref{thm:truth} applies to assignments that do not arise from a forward pass as well as to those that do. These include the assignments created by ablating or patching activations, by clamping units, or by demanding an output the network does not give. In each case $p_a$ records what remains consistent and $\partial p_a$ records where the conflict sits. Within a satisfied context every sub-face is in $p_a$, so reasoning there is classical.

\begin{definition}
We call the contexts of a scenario {\em paraconsistent} if every $\Sh(C)$ is nonempty but $\Gamma(\Sh)=\varnothing$. By Theorem~\ref{thm:truth}(iv), every assignment whose unit values are individually admissible then carries a contradiction $p_a\wedge\coneg p_a\neq\bot$, and this contradiction is confined to the failed contexts.
\end{definition}

\subsection{Fractional activation and the relaxation gap}
In the KS network, clipped ReLU values made an infeasible logical problem feasible. This, too, is general.

\begin{proposition}\label{prop:relax}
Let $O=\{0,1\}$ and suppose that distinct contexts share at most one unit. For $n\in[0,1]^X$:
\begin{enumerate}[nosep,label=(\roman*)]
\item $n$ is the vector of unit marginals of some compatible family of $\Dist\circ\Sh$ if and only if $n|_C\in\conv\Sh(C)$ for every context $C$;
\item $n$ is the vector of unit marginals of a distribution on global sections if and only if $n\in\conv\Gamma(\Sh)$.
\end{enumerate}
Consequently any $n$ that satisfies (i) and not (ii) has only contextual realizations.
\end{proposition}
\begin{proof}
The unit marginals of a distribution $e_C$ on $\Sh(C)$ form its mean, a point of $\conv\Sh(C)$, and every point of $\conv\Sh(C)$ is such a mean. A distribution on $\{0,1\}$ is determined by its mean, so families with equal unit marginals agree on overlaps of at most one unit. This gives (i). The same argument with $\Gamma(\Sh)$ in place of $\Sh(C)$ gives (ii).
\end{proof}

The set in (i) is a linear-programming relaxation of the set in (ii). {\em The relaxation gap is the contextuality of the scenario.} For the KS network the first set is the polytope $P$ of~\eqref{eq:P} and the second is empty. Units that take intermediate values can therefore represent states of affairs that no assignment of definite truth values, nor any mixture of such assignments, can represent. This constitutes a  precise sense in which {\em relaxing global consistency buys representational capacity}. The same gap appears in network verification, where replacing the graph of each ReLU by its convex hull yields solutions that satisfy every local constraint but correspond to no actual input~\cite{wong2018}, and is conjectured to impose a barrier on what relaxed verifiers can certify~\cite{salman2019}.

\subsection{Sharing of units  makes obstruction possible}
\begin{proposition}\label{prop:cyclic}
\begin{enumerate}[nosep,label=(\roman*)]
\item If the hypergraph $\cov$ is acyclic, every compatible family of $\Dist\circ\Sh$ comes from a distribution on $\Gamma(\Sh)$.
\item In a layered network, if two units have a common parent and a common child, then the hypergraph of contexts $\{C_j\}$ is not acyclic.
\end{enumerate}
\end{proposition}
\begin{proof}
(i) By Vorob'ev's theorem~\cite{vorobev1962} a compatible family $(e_C)$ on an acyclic hypergraph is the family of marginals of some distribution $d$ on $O^X$. (For finite supports this is the classical property of acyclic database schemes~\cite{beeri1983}.) Since each $e_C$ is supported on $\Sh(C)$, $d$ is supported on $\Gamma(\Sh)$. (ii) Let $j,k$ have common parent $p$ and common child $m$. The pairs $\{p,j\}$, $\{p,k\}$ and $\{j,k\}$ lie in $C_j$, $C_k$ and $C_m$. No context contains all three: a context that contains $p$ and a unit of the next layer contains only one unit of that layer. A hypergraph with such a triangle is not conformal, and acyclic hypergraphs are conformal~\cite{beeri1983}.
\end{proof}

By part (ii), essentially every network with a fully connected hidden layer of width two or more is cyclic, so nothing in its architecture rules an obstruction out. In the KS network the cycles come from using one unit for each vector. If the two occurrences of each vector are given separate units, the nine contexts become disjoint and there are $4^9$ global sections; the obstruction disappears, at the cost of doubling the first layer. {\em Economy of representation through shared features, and the possibility of irreconcilable contexts, are thus two aspects of the same design choice}. This suggests a connection with feature superposition~\cite{elhage2022}, where networks represent more features than they have units, at the price of interference between them.

\subsection{Linear regions as contexts}\label{sec:cells}
For ReLU networks there is also a geometric family of contexts. A ReLU network $N:\R^d\to\R$ is affine on each cell of a polyhedral complex $K$ covering $\R^d$~\cite{balestriero2018,grigsby2022}. Refining $K$ if necessary, assume that the sign of $N$ is constant on the relative interior of each cell. Order the cells by inclusion of faces, and let $\mathrm{Aff}(\sigma)$ be the set of affine functions on $\sigma$.

\begin{proposition}\label{prop:cells}
\begin{enumerate}[nosep,label=(\roman*)]
\item The affine pieces $N|_\sigma$ form a compatible family of $\mathrm{Aff}$, which glues to $N$ in the sheaf of continuous functions. It glues to a single affine function if and only if $N$ is affine.
\item Let $p=\{\sigma\in K: N\ge0\text{ on }\sigma\}$. Then $p$ is a down-set, and the union of the cells in $\partial p=p\wedge\coneg p$ is the topological boundary of $\{N\ge0\}$.
\end{enumerate}
\end{proposition}
\begin{proof}
(i) is immediate. (ii) Faces of a cell on which $N\ge0$ have the same property. The union of the cells in $p$ is $\{N\ge0\}$, because a cell whose relative interior meets this set lies in it by constancy of sign and continuity. The union of the cells in $\coneg p$ is the closure of $\{N<0\}$. Two subcomplexes intersect in the union of their common cells, so $\partial p$ covers $\{N\ge0\}\cap\overline{\{N<0\}}$, which is the boundary of $\{N\ge0\}$.
\end{proof}

Part (i) states a limit on local explanation. Gradients and local linear surrogates such as LIME~\cite{ribeiro2016} describe $N$ within a context. They agree where contexts meet, but no single linear account restricts to all of them. Part (ii) shows that both negations see the decision boundary. In the logic of closed regions it is where a property and its negation {\em both} hold. In the logic of open regions of Section~\ref{sec:inputlogic} it is where {\em neither} holds, since $\R^d\setminus(U\cup\neg U)$ is the boundary of $U=\{N>0\}$. The two boundaries coincide provided that $N$ takes both signs near each of its zeros. {\em The decision boundary therefore consistutes a gap for intuitionistic negation and an overlap for paraconsistent negation}.

\subsection{Depth as a filtration of logics}\label{sec:filtration}

A {\em filtration}   is a nested family of subobjects of  mathematical structure; for example subsets of a set. Subobjects in a filtration are (not necessarily strictly) ordered by a totally-ordered set such that any two subobjects are {\em comparable}. We here prove a key result; that neural depth constitutes a {\em filtration of logics}.

Let the activations be continuous, and let $g_\ell:\R^d\to\R^{n_\ell}$ be the map from the input to layer $\ell$, with $g_0$ the identity. Call a region of input space {\em expressible at layer $\ell$} if it has the form $g_\ell^{-1}(U)$ with $U$ open, that is, if membership can be observed robustly from the activations of layer $\ell$. Let $\tau_\ell$ be the family of such regions. It is closed under finite intersections and arbitrary unions, so it is a {\em frame}, and hence a Heyting algebra. For $U,V\in\tau_\ell$, write $U\Rightarrow_\ell V$ for the largest member of $\tau_\ell$ whose intersection with $U$ lies in $V$, and $\neg_\ell U$ for $U\Rightarrow_\ell\varnothing$.

\begin{theorem}[Filtration]\label{thm:filtration}
\begin{enumerate}[nosep,label=(\roman*)]
\item $\tau_0\supseteq\tau_1\supseteq\dots\supseteq\tau_L$, and each inclusion preserves finite conjunctions and arbitrary disjunctions.
\item For $U,V\in\tau_{\ell+1}$, $\;(U\Rightarrow_{\ell+1}V)\subseteq(U\Rightarrow_\ell V)$. In particular $\neg_{\ell+1}U\subseteq\neg_\ell U$.
\item For a continuous layer map $h$ and open $U,V$ in its codomain, $h^{-1}(U\Rightarrow V)\subseteq\bigl(h^{-1}U\Rightarrow h^{-1}V\bigr)$, with equality if $h$ is an open map. For $h=R$ on $\R$ the inclusion can be strict, even for negation.
\end{enumerate}
\end{theorem}
\begin{proof}
(i) If $g_{\ell+1}=h\circ g_\ell$ then $g_{\ell+1}^{-1}(U)=g_\ell^{-1}(h^{-1}U)$, and $h^{-1}U$ is open. Conjunction and disjunction are intersection and union at every layer. (ii) $U\Rightarrow_{\ell+1}V$ belongs to $\tau_\ell$ and its intersection with $U$ lies in $V$, so it is contained in the largest such member of $\tau_\ell$. (iii) The inclusion holds because preimage preserves intersections and inclusions. If $h$ is open and $W$ is open with $W\cap h^{-1}U\subseteq h^{-1}V$, then $h(W)$ is open with $h(W)\cap U\subseteq V$, so $W\subseteq h^{-1}(U\Rightarrow V)$. For $h=R$ and $U=(0,\infty)$ we have $\neg U=(-\infty,0)$ and $R^{-1}(\neg U)=\varnothing$, while $\neg R^{-1}(U)=(-\infty,0)$.
\end{proof}

In topos terminology, each continuous layer is a map of spaces and so induces a {\em geometric morphism} between the corresponding sheaf toposes. Its inverse image preserves the positive fragment of logic ($\wedge$, $\vee$, $\exists$), but in general not $\neg$ or $\Rightarrow$. This is the logic of what can be affirmed by finite observation. A step-function layer is discontinuous and induces no such morphism on $\mathrm{Sh}(\R^d)$, which is why the step network had to be treated over the discrete site $\cat$.

Theorem~\ref{thm:filtration} has three key consequences:
\vspace{15pt}
\begin{enumerate}[nosep]
\item \textbf{Early layers have the richer logic.} Every distinction available at layer $\ell+1$ is available at layer $\ell$, but in general not conversely. Whatever multiplicity of contexts the task may need has to be presented earlier.
\item \textbf{Refutation weakens with depth.} For a fixed output property $U$, the undecided region $\R^d\setminus(U\cup\neg_\ell U)$ can only grow as it is  assessed within the vocabulary of later layers.
\item \textbf{Margins restore negation.} After a ReLU, ``this feature is active'' has no robust refutation, because all inactive inputs are sent to the single boundary value 0. For ``this feature exceeds $\varepsilon$'', with $\varepsilon>0$, the refutation at the next layer is $(-\infty,\varepsilon)$, as it was before the ReLU. A positive margin is hence what makes classical reasoning about features legitimate.
\end{enumerate}
\vspace{15pt}
We note that networks with skip connections can be brought into layered form by adding identity units that carry  skipped values forward. The above theorem then applies, but in the case the chain descends more slowly, since later layers retain more of the earlier logic.

\section{Reconciliation as a function of depth}\label{sec:reconcile}

\subsection{The output threshold as a quantifier}
We can now give an account of what the final layers do with the contexts they receive. Consider a readout $y=R(\sum_{c=1}^m T_c-\theta)$, where $T_c\in[0,1]$ is the degree to which context $c$ is satisfied. This includes the KS network, with $m=9$ and $\theta=8$.

\begin{proposition}\label{prop:threshold}
Let $s=\sum_cT_c$.
\begin{enumerate}[nosep,label=(\roman*)]
\item If $y>0$ then more than $\theta$ contexts have $T_c>0$. If all $T_c$ are binary, $y>0$ if and only if more than $\theta$ contexts are satisfied. So $\theta\in[0,1)$ gives the quantifier ``some context'', and $\theta\in[m-1,m)$ gives ``every context''.
\item For finite (or compact) positive and negative sets $A_+,A_-$ on which $s$ is continuous, some $\theta$ gives $y>0$ on $A_+$ and $y=0$ on $A_-$ if and only if $\max_{A_-}s<\min_{A_+}s$. The admissible thresholds are $\theta\in[\max_{A_-}s,\ \min_{A_+}s)$.
\end{enumerate}
\end{proposition}
\begin{proof}
(i) Each $T_c\le1$, so the number of nonzero terms is at least $s>\theta$. For binary $T_c$ it equals $s$. (ii) The conditions are $\theta<s$ on $A_+$ and $\theta\ge s$ on $A_-$.
\end{proof}

The bias setting  therefore acts as a trade-off between existential and universal readings of the contexts, with its setting  constrained only by the requirements of the classification  task. For the problem of Section~\ref{sec:problem}, $s(x^\ast)=9$ and $s(\xneg)=\tfrac{15}{2}$, so every $\theta\in[\tfrac{15}{2},9)$ separates the class means. The network is not obliged to demand full agreement, only more than the negative class provides. This is the sense in which contexts are reconciled {\em in so far as the discrimination problem requires it}. For binary first-layer values, by contrast, the choice matters logically: with $\theta=8$ no assignment is accepted, whereas with $\theta=7$ there are 234.

The KS output can also be written as
\begin{equation}\label{eq:incons}
y=R\Bigl(1-\sum_{c=1}^{9}\min\bigl(1,|\Sigma_c-1|\bigr)\Bigr),
\end{equation}
that is, one minus a total inconsistency, cut off at zero. This is a relative of Robinson's consistency radius for assignments to sheaves~\cite{robinson2018}, and it plays a role analogous to that of the contextual fraction~\cite{abm2017} as a graded measure of failure to be global.

\subsection{Do trained networks reconcile with depth?}\label{sec:depthexp}
\begin{figure}[t]
\centering
\begin{tikzpicture}
\begin{axis}[width=0.65\textwidth,height=6.6cm,xlabel={Hidden layer $\ell$},ylabel={$\rho_\ell$ (within-class / between-class)},
 xtick={1,...,5},ymin=0.2,ymax=1.08,xmin=0.7,xmax=5.3,grid=major,grid style={gray!20},
 legend style={at={(1.03,0.5)},anchor=west,draw=none,font=\footnotesize,cells={align=left}},legend cell align=left]
\addplot+[blue!70!black,mark=*,mark options={solid},solid,thick,error bars/.cd,y dir=both,y explicit] coordinates {(1,0.560) +- (0,0.013) (2,0.492) +- (0,0.020) (3,0.454) +- (0,0.033) (4,0.367) +- (0,0.040) (5,0.306) +- (0,0.016)};\addlegendentry{trained}
\addplot+[gray!80!black,mark=square*,mark options={solid},solid,thick,error bars/.cd,y dir=both,y explicit] coordinates {(1,0.701) +- (0,0.019) (2,0.760) +- (0,0.022) (3,0.779) +- (0,0.046) (4,0.789) +- (0,0.044) (5,0.805) +- (0,0.037)};\addlegendentry{untrained}
\addplot+[red!70!black,mark=triangle*,mark options={solid},solid,thick,error bars/.cd,y dir=both,y explicit] coordinates {(1,0.726) +- (0,0.011) (2,0.784) +- (0,0.014) (3,0.885) +- (0,0.019) (4,0.976) +- (0,0.009) (5,0.980) +- (0,0.008)};\addlegendentry{permuted labels, true classes}
\addplot+[red!70!black,mark=o,mark options={solid},dashed,thick,error bars/.cd,y dir=both,y explicit] coordinates {(1,0.998) +- (0,0.001) (2,0.985) +- (0,0.002) (3,0.899) +- (0,0.034) (4,0.714) +- (0,0.075) (5,0.470) +- (0,0.061)};\addlegendentry{permuted labels, assigned classes}
\end{axis}
\end{tikzpicture}
\caption{Ratio of within-class to between-class distance between activation contexts, by depth, in constant-width ReLU networks. Points are means over ten seeds and bars are one standard deviation. Solid lines use held-out inputs and their true classes. The dashed line uses training inputs and the permuted labels the network was actually fitted to.}
\label{fig:depth}
\end{figure}
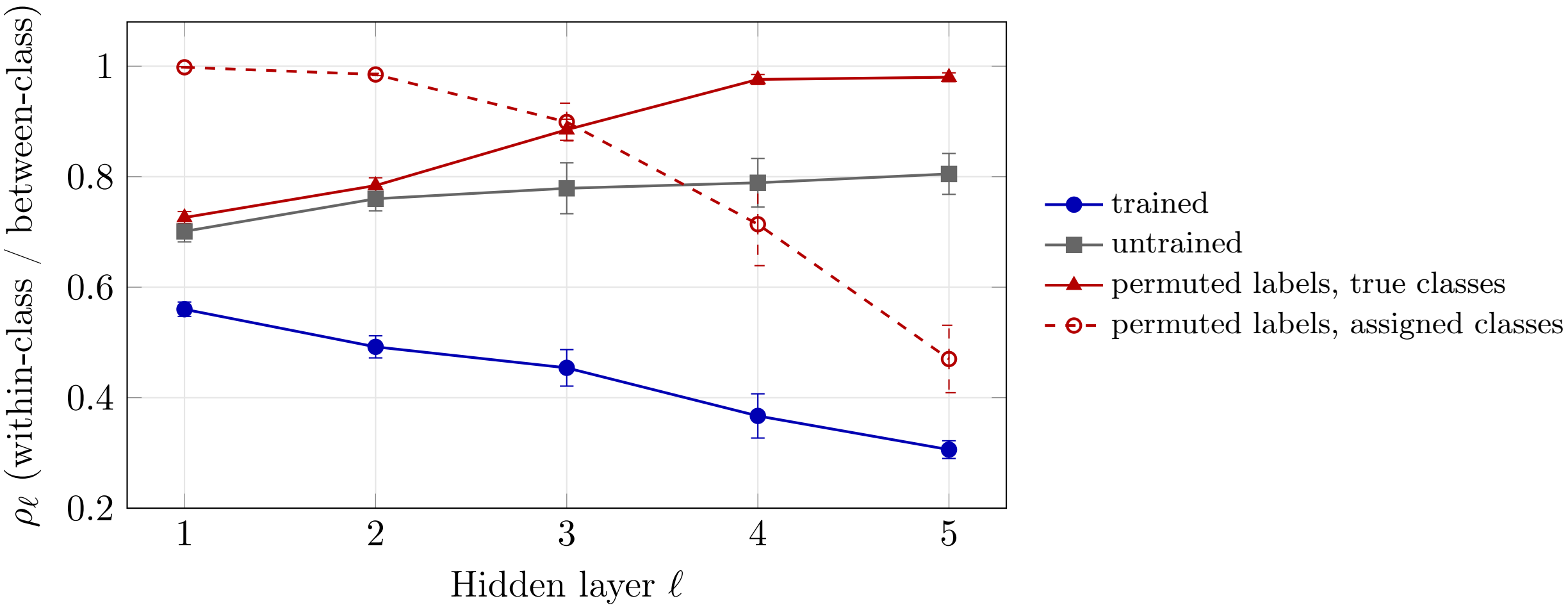

Theorem~\ref{thm:filtration} states that later layers {\em can only} merge distinctions. It does not, however, state that training impels them merge the correct ones, or that this occurs gradually with depth. To qualitatively assess behavior we test  on a simple standard problem. Fully connected ReLU networks with five hidden layers of 64 units (so that depth is not confounded with width), were trained on the $8\times8$ handwritten digits UCI dataset~\cite{ucldigit1998}. The {\em activation context} of an input at a layer is its set of active units. For each layer we computed
\[
\rho_\ell=\frac{\text{mean Hamming distance between activation contexts of same-class inputs}}{\text{mean Hamming distance between those of different-class inputs}}.
\]
$\rho_\ell=1$ means that same-class inputs are no more likely to share a context than others. Smaller values mean that inputs of a class are treated in a common context. We compared trained networks, the same networks before training, and networks trained to fit randomly permuted labels, over ten random seeds (Figure~\ref{fig:depth}, Appendix~\ref{app4}).

In the trained networks (mean test accuracy $96.5\%$), $\rho_\ell$ falls from $0.56$ in the first layer to $0.31$ in the fifth, and it falls at every layer for every seed. In the untrained networks it rises, from $0.70$ to $0.80$. In this setting, then, {\em reconciliation with depth is a product of training and not of architecture}. The networks fitted to permuted labels serve to isolate what kind of product of training. With respect to the true classes $\rho_\ell$ rises to $0.98$, so by this measure the class structure visible in the first layer has all but vanished by the last. With respect to the labels they were actually given, it stays close to 1 in the first two layers and then falls to $0.47$. These networks also reconcile, but they reconcile what was demanded of the classification task, and, as the input offers no support for the grouping, they do so relatively late. This is precisely the behavior expected if reconciliation is driven by the discrimination problem.

This pattern correlates with the progressive collapse of within-class variability observed in deep classifiers late in training~\cite{papyan2020}. What the present interpretation adds to this narrative is an account of {\em what} is being merged. It is not only that features cluster, but that inputs initially described in different contexts, by different sets of active units and hence by different affine maps, {\em come to be described in a common context}. Note that this experiment is small and concerns one dataset and one architecture;  it is to be regarded as an illustration of the above fully general thesis rather than as a proof of the utility of its associated narrative.

\section{Discussion and future directions}\label{sec:discussion}

\subsection{A general sheaf-theoretic perspective}
We began with consideration of an illustrative network whose contextual logic was architected by hand in relation to a contrived classification problem designed to elicit an implementation of the KS theorem and extrapolated from this case to demonstrate that {\em the same logic is capable of describing layered networks in general}. Every such network, whether ReLU or not, hence constitutes a presheaf of local constraints whose global sections are its forward passes (Theorem~\ref{thm:universal}). Every assignment of values to its units has associated truth value, along with {\em two} negations that distinguish what is undecided from what is in conflict (Theorem~\ref{thm:truth}).    Via   co-Heyting negation, contradictions  in which $p_a\wedge\coneg p_a$ is nonzero are {\em paraconsistenly contained},  confined to failing contexts without spreading to the remainder of the network, allowing useful inference to continue. For continuous activations, and in particular for all simple ReLU networks, the layers form a descending chain of logics connected by maps that preserve affirmation but not negation (Theorem~\ref{thm:filtration}). Boolean logic  may be recovered in two ways: inside a single satisfied context, and by double-negation sheafification, which discards the joint constraints altogether. Neither, however, is capable of describing the network as a whole.

To our knowledge, the use of Kochen--Specker contextuality and of the paired Heyting and co-Heyting negations to describe classical feed-forward networks is novel. This reading is fully complementary with the cellular-sheaf encoding of~\cite{bosca2026}, which gives a dynamics for reaching the global section when one exists, and to the architectural toposes of~\cite{belfiore2021}. Our emphasis here is on what can be said when a global section does {\em not} exist.

\subsection{Representativity before reconciliation}
The outlined  topos-theoretic view further suggests a rationale  as to why layered networks prove disproportionately  effective as learners. Any learning system required to be globally consistent at every stage of inference could represent only what definite truth values, or combinations of them, are capable of representing. A layered network is not so constrained, however. Early layers may thus hold a family of contexts that share units and impose requirements that could not all be met by definite truth values in order to enhance representatively of the problem. Two results underpin this: Proposition~\ref{prop:relax} shows that intermediate values represent points outside the convex hull of the consistent assignments, and Proposition~\ref{prop:cyclic} shows that this possibility arises from sharing units, which also permits the representation to be  economical.

Later layers then impose consistency, {\em but only to the extent that the output depends on it}. Proposition~\ref{prop:threshold} makes this explicit for a threshold-based readout, and Theorem~\ref{thm:filtration} explains why the ordering of contexts and requirements cannot be reversed: distinctions merged early cannot be recovered, so premature reconciliation is irreversible, while deferred reconciliation is not. Intuitively, this picture consorts with the many-to-few morphology of typical neural networks; however the results of Section~\ref{sec:depthexp} indicate that narrowing is {\em not necessary for it} -the tested constant-width networks exhibit the same characteristics following training.

\subsection{Concrete advantages of the proposed framework}
\begin{enumerate}[nosep,label=\arabic*)]
\item \textbf{Extending implication externally.} Output properties of one or several networks on the same input space are open regions, and can be combined by the Heyting operations with guaranteed soundness. $U\Rightarrow V=\interior\bigl((\R^d\setminus U)\cup V\bigr)$ is the {\em largest} open region on which the rule ``if $U$ then $V$'' holds, so a rule relating two outputs is extended as far as it robustly can be, without retraining. For continuous scores the positive part is itself computable by a ReLU network, since $\{f>0\}\cap\{g>0\}=\{\min(f,g)>0\}$, and similarly for unions with $\max$.
\item \textbf{Extending implication internally.} Within a satisfied context, or on a single linear region, reasoning is classical, and conclusions may be chained freely. By Theorem~\ref{thm:truth}, $p_a$ specifies exactly how far such a chain may be carried before it strays into a context where its premises are not jointly admissible.
\item \textbf{Localizing conflict.} When a demanded output, an ablation or a patched activation is inconsistent with the rest of the network, $\partial p_a$ identifies the units involved. Co-Heyting negation ensures that the conflict does not invalidate conclusions drawn elsewhere.
\item \textbf{Principled abstention.} The region outside $U\cup\neg U$, or outside $U_\varepsilon\cup\neg U_\varepsilon$ for a margin $\varepsilon$, is neither affirmed nor refuted. A classifier that reports three outcomes in this way utilizes the logic it contains implicitly.
\item \textbf{Robustness as truth.} Since $x\in\tv\varphi$ means that $\varphi$ holds near $x$, robustness certification is the evaluation of an internal truth value rather than an additional requirement. The KS network shows why this matters: its condition $y=1$ holds at a point and is internally false, while $y>0$ is internally true on a certified region.
\item \textbf{A vocabulary for verification.} Verification asks whether $\Sh_\varphi$ has a global section, and the spurious solutions of convex relaxations are compatible families that do not glue. Cohomological methods developed to detect contextuality~\cite{abklm2015} are therefore candidates for cheap, incomplete infeasibility certificates.
\item \textbf{Limits of explanation/Bounds of explainable AI (XAI).} Proposition~\ref{prop:cells} sets out when local explanations can be combined into a global one: for a continuous piecewise-linear network, only if it is affine. Failure of agreement between local explanations {\em is to be expected and carries information}.
\end{enumerate}

\subsection{Limitations}
 We do not claim, in either theoretical or practical terms,  to have demonstrated that KS-type obstructions arise spontaneously  during training.  Rather, Theorem~\ref{thm:universal} is intended a representation theorem: {\em it demonstrates that the logic applies universally, but not that it is informative in every case}. For a trained network the relevant contexts must be chosen, for example as the inputs of individual units or as linear regions, and results depend on that choice. Computing global sections is intractable in general. 

Though in principle a legitimate end-point of learning, the exemplar KS network is given for illustrative purposes, and is not directly learned from data. Hence, although gradient descent would not leave this solution state, and is capable of returning to a zero-loss solution from nearby, none of the tested random initializations in practice led to it.  Finally, co-Heyting negation is well behaved on a fixed poset or complex but, unlike  Heyting operations, is not preserved by change of base in general, so its use across different networks requires care.

\subsection{Future directions}
\begin{enumerate}[nosep,label=\arabic*)]
\item \textbf{Empirical search for natural obstructions.} Given a trained network, individual classifier/detectors over a layer  define contexts such that it is then pertinent to ask which sets of classifiers/detectors can be active together for binary, fractional and actually-realized values of the layer below. The gap between the first two constitutes the relaxation gap of Proposition~\ref{prop:relax}, and would be conjectured to grow with increasing superposition.
\item \textbf{Attention.} An  attention head~\cite{vaswani2017} produces, for each query, a probability distribution over positions. A transformer layer can therefore be treated as a family of local distributions. It is an open problem to determine  a transformer-specific notion of context under which their compatibility, and the obstruction to a common global distribution, becomes informative.
\item \textbf{Cohomology.} The parity argument has an implicitly cohomological form. A computable obstruction class for $\Sh_\varphi$ in ReLU networks would connect the present approach with that of~\cite{bosca2026}.
\item \textbf{Quantum neural networks.} The Born-rule activation of Section~\ref{sec:sheaf} satisfies every context for every nonzero input. How far classical networks can approximate this behavior, and at what requirement of layer width,  constitutes {\em a well-posed way to compare quantum and classical networks}.
\end{enumerate}

\section{Conclusion}
A classical neural network can be shown to embody the Kochen--Specker theorem of quantum theory, thereby implicating a logic of contexts: with two-valued units the demand for global consistency is unsatisfiable; with ReLU units it is satisfied at exactly one point, and a weaker demand suffices to classify. The mathematical structure that naturally accommodates  this, namely a presheaf of local constraints with an intuitionistic logic of partial truth and a paraconsistent logic of localized conflict, is shown to apply to {\em every} layered feed-forward network. This gives rise to a perspective in which  networks succeed by representing multiple contexts in earlier layers and only  reconciling them in later layers, and only to the extent that the classification problem requires.

\section{Generative AI declaration}
During the preparation of this work, the author used Anthropic Claude to assist with experimental code implementation, proof derivation, TikZ figure generation, literature organization, and manuscript drafting and editing. All generated code, experimental outputs, analytical claims, citations, and text were thoroughly reviewed, verified, and edited by the author, who takes full responsibility for the integrity and content of the publication.

\appendix
\section{The step-function network}\label{app1}
This network does not solve the classification problem of Section~\ref{sec:problem}, since its output is always 0, however, its weight-structure will serve as a key illustration throughout the paper. The first hidden layer consists of 18 units with the weight vectors of Table~\ref{tab:vec}. The final column of the table is an organizational grouping, used to label the binary test constraints; it is not itself a parameter.

\begin{table}[h]
\centering\small
\begin{tabular}{lll}
\toprule
Neuron & Weight vector $w_i$ & Columns \\
\midrule
$n_{1}$ & $(0, 0, 0, 1)$ & 1, 2 \\
$n_{2}$ & $(0, 0, 1, 0)$ & 1, 5 \\
$n_{3}$ & $(1, 1, 0, 0)$ & 1, 3 \\
$n_{4}$ & $(1, -1, 0, 0)$ & 1, 7 \\
$n_{5}$ & $(0, 1, 0, 0)$ & 2, 5 \\
$n_{6}$ & $(1, 0, 1, 0)$ & 2, 8 \\
$n_{7}$ & $(1, 0, -1, 0)$ & 2, 4 \\
$n_{8}$ & $(1, -1, 1, -1)$ & 3, 4 \\
$n_{9}$ & $(1, -1, -1, 1)$ & 3, 6 \\
$n_{10}$ & $(0, 0, 1, 1)$ & 3, 7 \\
$n_{11}$ & $(1, 1, 1, 1)$ & 4, 6 \\
$n_{12}$ & $(0, 1, 0, -1)$ & 4, 8 \\
$n_{13}$ & $(1, 0, 0, 1)$ & 5, 9 \\
$n_{14}$ & $(1, 0, 0, -1)$ & 5, 6 \\
$n_{15}$ & $(0, 1, -1, 0)$ & 6, 9 \\
$n_{16}$ & $(1, 1, -1, 1)$ & 7, 8 \\
$n_{17}$ & $(1, 1, 1, -1)$ & 7, 9 \\
$n_{18}$ & $(-1, 1, 1, 1)$ & 8, 9 \\
\bottomrule
\end{tabular}
\caption{Weight vectors of the 18 first-layer neurons. The third column lists the two columns of $T_C$ in which each vector appears.}
\label{tab:vec}
\end{table}

\begin{figure}[htbp]
\centering

\def\KSvectors{
    1/0/0/0/1,
    2/0/0/1/0,
    3/1/1/0/0,
    4/1/-1/0/0,
    5/0/1/0/0,
    6/1/0/1/0,
    7/1/0/-1/0,
    8/1/-1/1/-1,
    9/1/-1/-1/1,
    10/0/0/1/1,
    11/1/1/1/1,
    12/0/1/0/-1,
    13/1/0/0/1,
    14/1/0/0/-1,
    15/0/1/-1/0,
    16/1/1/-1/1,
    17/1/1/1/-1,
    18/-1/1/1/1}
\def\KSmembers{1/1/2, 2/1/5, 3/1/3, 4/1/7, 5/2/5, 6/2/8, 7/2/4, 8/3/4, 9/3/6, 10/3/7, 11/4/6, 12/4/8, 13/5/9, 14/5/6, 15/6/9, 16/7/8, 17/7/9, 18/8/9}
\resizebox{\textwidth}{!}{%
\begin{tikzpicture}[
    x=1cm, y=1cm,
    neuron/.style={draw, rounded corners=2pt, minimum height=0.38cm, inner sep=1.5pt, font=\scriptsize},
    inp/.style={neuron, fill=blue!10, draw=blue!55!black, minimum width=1.15cm},
    vec/.style={neuron, fill=green!12, draw=green!40!black, minimum width=2.6cm},
    gate/.style={neuron, fill=yellow!22, draw=yellow!50!black, minimum width=2.0cm},
    xorn/.style={neuron, fill=orange!22, draw=orange!65!black, minimum width=1.7cm},
    outn/.style={neuron, fill=red!15, draw=red!55!black, minimum width=1.7cm, minimum height=0.65cm},
    hdr/.style={font=\footnotesize\bfseries, align=center, text width=3.2cm},
    wpos/.style={-{Stealth[length=2pt]}, blue!70!black, line width=0.3pt, opacity=0.55},
    neg/.style={-{Stealth[length=2pt]}, red!75!black, line width=0.3pt, opacity=0.7},
  ]
  \def\xIn{0}\def\xVec{3.4}\def\xGate{7.4}\def\xXor{10.6}\def\xOut{13.4}
  \def\dy{0.5}\def\ymid{-4.25}

  \foreach \j in {1,...,4}
    \node[inp] (x\j) at (\xIn, {\ymid + (2.5-\j)*0.9}) {$x_{\j}$};

  \foreach \i/\a/\b/\c/\d in \KSvectors
    \node[vec] (n\i) at (\xVec, {-\dy*(\i-1)}) {$n_{\i}$\;$(\a,\b,\c,\d)$};

  \foreach \c in {1,...,9} {
    \node[gate] (A\c) at (\xGate, {-\dy*(2*\c-2)}) {$C_{\c}$: $\Sigma\ge1$};
    \node[gate] (B\c) at (\xGate, {-\dy*(2*\c-1)}) {$C_{\c}$: $\Sigma\ge2$};
  }

  \foreach \c in {1,...,9}
    \node[xorn] (X\c) at (\xXor, {\ymid + (5-\c)*0.9}) {$\mathrm{XOR}_{\c}$};

  \node[outn] (y) at (\xOut, \ymid) {$y$: AND};

  \node[hdr] at (\xIn,   0.8) {Input\\(4)};
  \node[hdr] at (\xVec,  0.8) {Hidden 1\\(18 vector units)};
  \node[hdr] at (\xGate, 0.8) {Hidden 2\\(18 units)};
  \node[hdr] at (\xXor,  0.8) {Hidden 3\\(9 XOR units)};
  \node[hdr] at (\xOut,  0.8) {Output\\(1)};

  \begin{pgfonlayer}{background}
    \foreach \i/\a/\b/\c/\d in \KSvectors
      \foreach \j/\w in {1/\a, 2/\b, 3/\c, 4/\d} {
        \ifnum\w>0 \draw[wpos] (x\j.east) -- (n\i.west); \fi
        \ifnum\w<0 \draw[neg] (x\j.east) -- (n\i.west); \fi
      }
    \foreach \i/\p/\q in \KSmembers
      \foreach \c in {\p, \q} {
        \draw[wpos] (n\i.east) -- (A\c.west);
        \draw[wpos] (n\i.east) -- (B\c.west);
      }
    \foreach \c in {1,...,9} {
      \draw[wpos] (A\c.east) -- (X\c.west);
      \draw[neg] (B\c.east) -- (X\c.west);
      \draw[wpos] (X\c.east) -- (y.west);
    }
  \end{pgfonlayer}
\end{tikzpicture}%
}
\caption{The 4--18--18--9--1 step-function network. Hidden 1: $n_i=H(w_i\cdot x)$. Hidden 2: $\OR_c=H(\Sigma_c-0.5)$ and $\TWO_c=H(\Sigma_c-1.5)$. Hidden 3: $\XOR_c=H(\OR_c-\TWO_c-0.5)$. Output: $y=H(\sum_c\XOR_c-8.5)$. Blue edges have weight $+1$ and red edges $-1$; zero weights are omitted.}
\label{fig:step}
\end{figure}
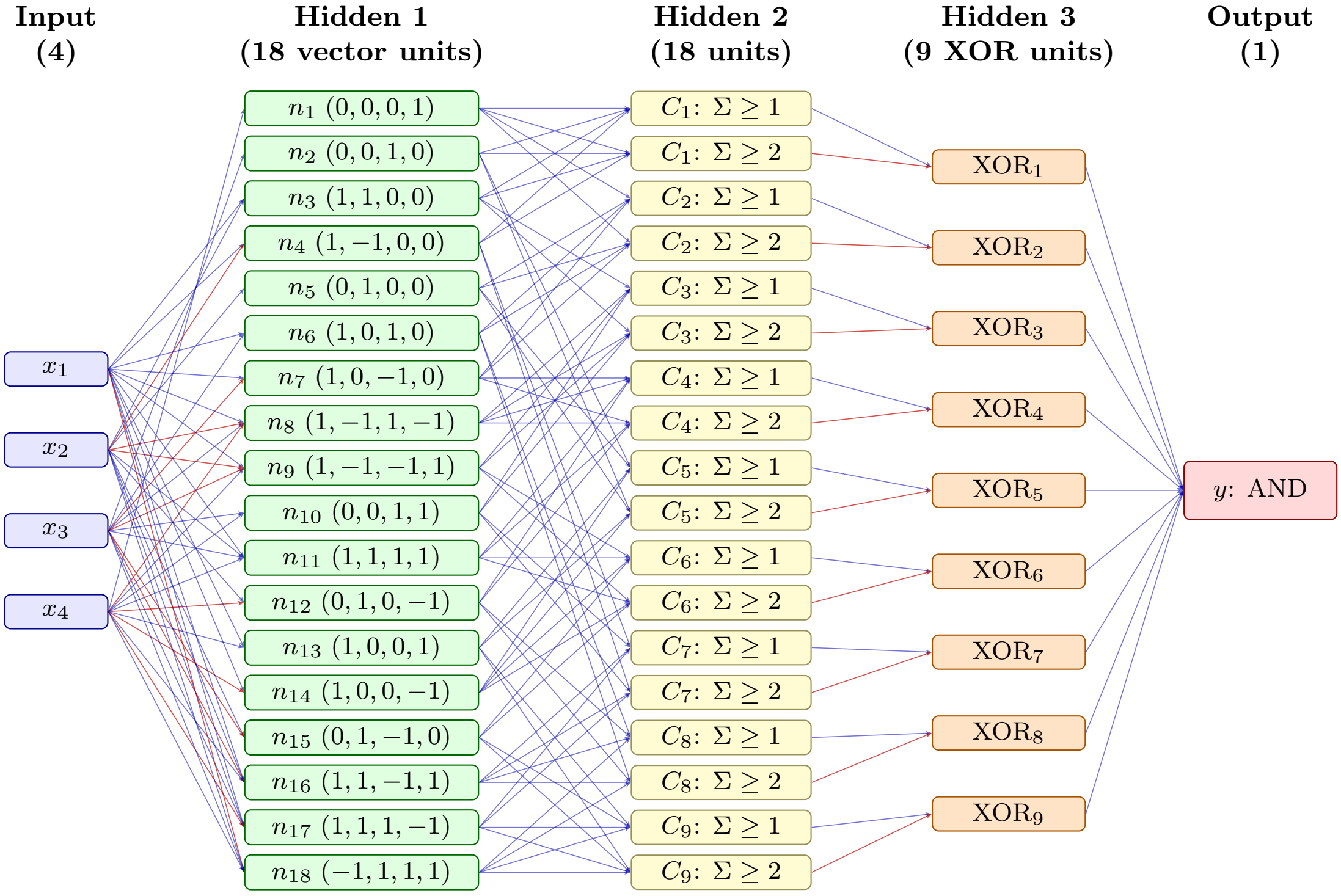

The activations are step functions, $H(z)=1$ if $z>0$ and $H(z)=0$ otherwise. They provide no learning gradient, and the network is not considered a learning end-point. The layers are as follows (Figure~\ref{fig:step}).
\begin{itemize}[nosep]
\item \textbf{Hidden 1 (18 units):} $n_i=H(w_i\cdot x)$.
\item \textbf{Hidden 2 (18 units, two per column):} $\OR_c=H(\Sigma_c-0.5)$ and $\TWO_c=H(\Sigma_c-1.5)$.
\item \textbf{Hidden 3 (9 units):} $\XOR_c=H(\OR_c-\TWO_c-0.5)$, which equals 1 exactly when $\Sigma_c=1$ (a many-input ``exactly one'' XOR).
\item \textbf{Output:} $y=H\bigl(\sum_c \XOR_c-8.5\bigr)$, a nine-input AND.
\end{itemize}

\section{The ReLU network}\label{app2}
This network is a zero-loss solution to the classification problem of Section~\ref{sec:problem}. Its weights mirror those of the step-function network, but it uses only the learnable activation $R(z)=\max(0,z)$. Its unit widths are 4--36--27--9--1.
\begin{itemize}[nosep]
\item \textbf{Hidden 1 (36 units, two per vector):} $p_i=R(w_i\cdot x)$ and $q_i=R(w_i\cdot x-1)$. Only their difference is used downstream:
\[
n_i=p_i-q_i=\clip(w_i\cdot x,0,1)=\min\bigl(\max(w_i\cdot x,0),1\bigr).
\]
\item \textbf{Hidden 2 (27 units, three per column):} $a_c=R(\Sigma_c)$, $b_c=R(\Sigma_c-1)$, $d_c=R(\Sigma_c-2)$, where $\Sigma_c=\sum_{i\in C_c}(p_i-q_i)$ is formed linearly in the weights.
\item \textbf{Hidden 3 (9 units):} $\XOR_c=R(a_c-2b_c+d_c)$. This is the tent function~\eqref{eq:tent} of $\Sigma_c$: it rises from 0 at $\Sigma_c=0$ to 1 at $\Sigma_c=1$, falls back to 0 at $\Sigma_c=2$, and is 0 beyond.
\item \textbf{Output:} $y=R\bigl(\sum_c\XOR_c-8\bigr)$.
\end{itemize}

\section{Exact verification}\label{app3}
The following were checked computationally via exact arithmetic. Each network output was encoded in Z3~\cite{z3} as a piecewise-linear function with rational coefficients, and each claim was established by showing its negation to be unsatisfiable.
\begin{itemize}[nosep]
\item No $x\neq x^\ast$ satisfies $\Sigma_1=\dots=\Sigma_9=1$ (Theorem~\ref{thm:unique}).
\item No $x$ with $\lVert x-x^\ast\rVert_\infty\le0.038$ has $y\le0$, and no $x$ with $\lVert x-\xneg\rVert_\infty\le0.068$ has $y>0$ (Proposition~\ref{prop:zero}).
\end{itemize}
The set $\{y>0\}$ is not confined to a small neighborhood of $x^\ast$. Sampling suggests that it occupies about $0.017\%$ of $[-2,2]^4$, with $y<1$ throughout except at $x^\ast$.

Proposition~\ref{prop:nn} was confirmed by enumerating all $2^{18}$ assignments. The number satisfying exactly $k$ of the nine contexts is:

\begin{center}\small
\begin{tabular}{l*{10}{r}}
\toprule
$k$ & 0 & 1 & 2 & 3 & 4 & 5 & 6 & 7 & 8 & 9\\
\midrule
Assignments & 30550 & 59760 & 66780 & 51768 & 33264 & 13248 & 5748 & 792 & 234 & 0\\
\bottomrule
\end{tabular}
\end{center}

As a check on the general statement, all parts of Theorem~\ref{thm:truth} were also tested on 13{,}544 assignments drawn from 400 randomly generated constraint scenarios, without exception.

\section{Experimental details}\label{app4}
\paragraph{Stability of the KS network.} For mean squared error (MSE) loss on the two class centroids $x^\ast$ and $\xneg$, at the exact weights indicated for the KS network loss is 0, as are all gradient components. For each noise band, 20 perturbed copies are trained by full-batch gradient descent with learning rate $10^{-4}$ for at most 20{,}000 steps. A run is terminated if the loss falls below $10^{-10}$.

\begin{center}\small
\begin{tabular}{lrrr}
\toprule
Noise s.d. & Median initial loss & Solved & Started with $y(x^\ast)=0$\\
\midrule
0.005 & 0.006 & 20/20 & 0/20\\
0.01 & 0.026 & 20/20 & 0/20\\
0.02 & 0.100 & 17/20 & 3/20\\
0.05 & 0.500 & 9/20 & 11/20\\
\bottomrule
\end{tabular}
\end{center}

The solved runs and the runs with zero initial output are complementary at every noise level. The networks settle at a nearby zero-loss solution and do not return to the KS weights exactly, as is to be expected on a degenerate solution set. For the comparison with random initialization, 20 networks of the same widths (with a linear output unit) were trained with Adam at learning rate $10^{-3}$ for at most 5{,}000 steps. Of these, 19 reached loss below $10^{-8}$, and none had weights that round to those of the KS network. The tests conform to expectation of both  the singular nature of the $\xneg$ positive class centroid, and to the general degeneracy of the overall classification problem. 

\paragraph{Depth experiment.} The evaluation data are the 1{,}797 images of $8\times8$ handwritten OCR digits in the reference UCI dataset~\cite{ucldigit1998}, scaled to $[0,1]$ and centered, with a stratified 70/30 split per seed (so 540 test images). Tested networks  consist of  five hidden layers of 64 ReLU units and a linear 10-way output. They were trained with Adam (learning rate $10^{-3}$, batch size 64, cross-entropy loss) for 150 epochs with true labels, or 400 with permuted labels. Training accuracy was at least $99.9\%$ for every trained network. Test accuracy was $96.5\%$ with true labels, and at chance ($9.9\%$) both before training and with permuted labels. One of the ten untrained networks had a fifth layer that was inactive for every input, so that $\rho_5$ is undefined; it is omitted from the mean at that layer.

\end{document}